\pdfoutput=1

\documentclass[10pt,twocolumn,letterpaper]{article}

\usepackage[pagenumbers]{cvpr}

\renewcommand{\paragraph}[1]{\vspace{.5em}\noindent\textbf{#1.}}

\usepackage{booktabs}
\usepackage{multirow}
\usepackage{graphicx}
\usepackage{makecell}
\usepackage{pifont}
\usepackage[normalem]{ulem}

\useunder{\uline}{\ul}{}
\newcommand{\venue}[1]{\,{\scriptsize\color{gray}#1}}

\newcommand{\cmark}{\ding{51}}
\newcommand{\xmark}{\ding{55}}

\usepackage{colortbl}
\definecolor{bestc}{HTML}{9CD5EF}  \definecolor{secondc}{HTML}{C2E3D0}  \newcommand{\best}[1]{\cellcolor{bestc}\textbf{#1}}
\newcommand{\second}[1]{\cellcolor{secondc}#1}
\newcommand{\swatch}[2]{{\setlength{\fboxsep}{1.5pt}\smash{\colorbox{#1}{#2}}}}   
\definecolor{cvprblue}{rgb}{0.21,0.49,0.74}
\usepackage[pagebackref,breaklinks,colorlinks,allcolors=cvprblue]{hyperref}

\def\confName{CVPR}
\def\confYear{2027}

\title{ADEPT: Robust Generative Depth Estimation from Any Depth Prompt}

\author{Kun Wang \qquad Na Zhao\textsuperscript{\ding{41}}\\
Singapore University of Technology and Design\\
}

\begin{document}

\twocolumn[{\renewcommand\twocolumn[1][]{#1}\maketitle
	\begin{center}
		\centering
		\captionsetup{type=figure}
		\includegraphics[width=\textwidth]{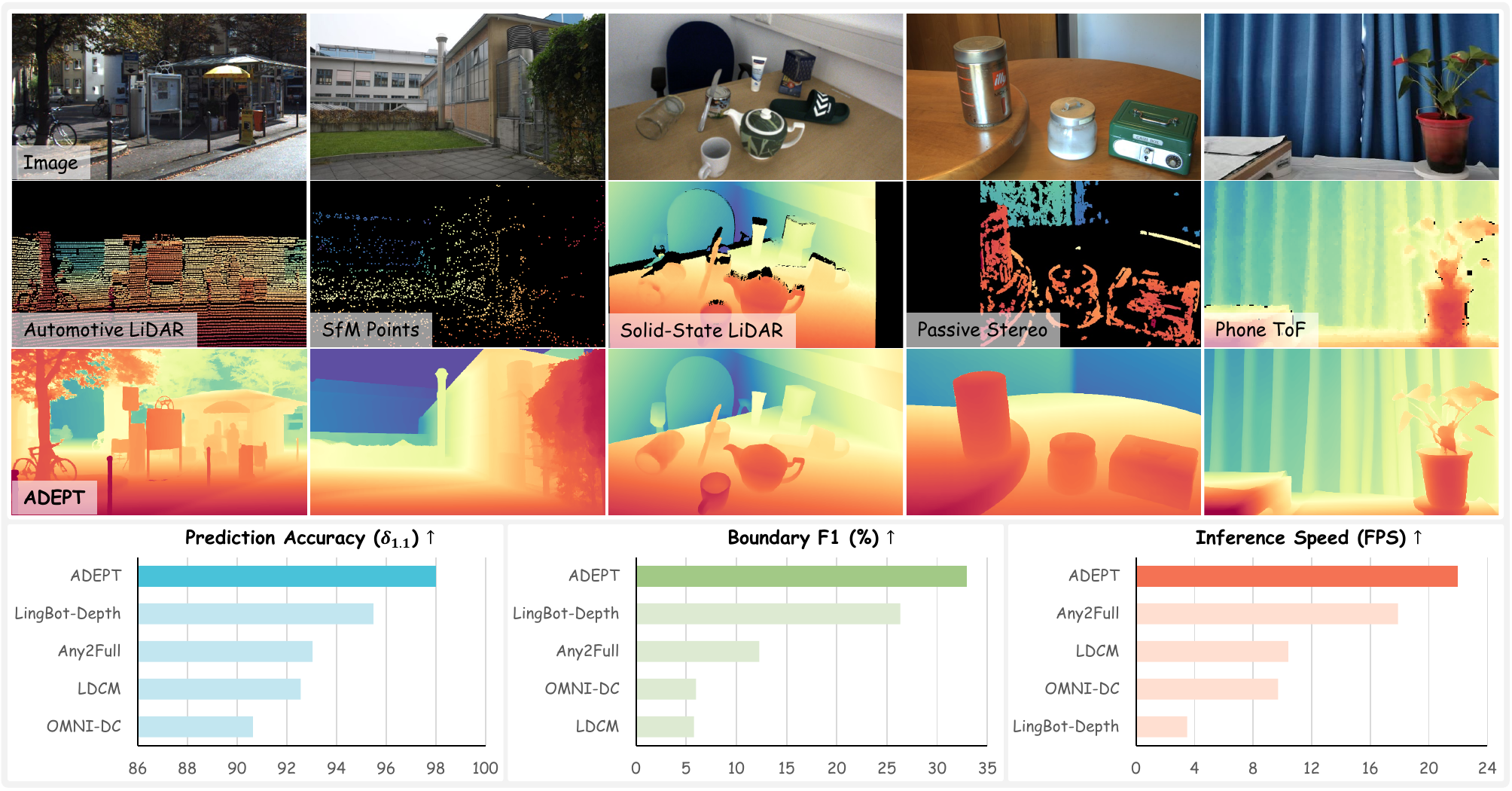}
		\captionof{figure}{
			\textbf{ADEPT} is a generative depth estimation model that produces
			accurate, high-fidelity metric depth from any depth prompt captured by real sensors.
			A single zero-shot model achieves higher accuracy, finer detail, and faster inference than
			prior methods.
		}
		\label{fig:teaser}
	\end{center}}]

\begin{abstract}

We present \textbf{A}ny-prompt \textbf{DEP}th genera\textbf{T}or, a pixel-space diffusion model that generates sharp metric depth from any depth prompt. Real-world applications demand robust, high-fidelity, and low-latency depth estimation from sensor-derived prompts, which vary widely in density and layout and often contain errors. Existing methods struggle to meet these demands. They either entangle the prompt with image features, leaving erroneous readings without an independent check, or enforce it as a hard constraint that propagates them into the output. Generative approaches recover finer detail, yet remain bounded by latent compression and often require iterative inference. We meet all three demands with a single conditional generator. Its conditioning path encodes the raw readings in each patch with a point-set tokenizer and verifies the resulting tokens against an image branch that never sees the prompt. With the prompt reduced to verified evidence, we generate depth rather than complete it, using a pretrained pixel-space image generator that queries an evidence memory of prompt and image features. A lightweight pixel-level refiner then restores detail lost to patchification. Single-step inference without prompt pre-filling keeps latency low. Trained solely on synthetic data, ADEPT achieves state-of-the-art zero-shot accuracy on six real-sensor benchmarks, with markedly sharper boundaries and lower latency than existing methods.

\end{abstract} \section{Introduction}
\label{sec:intro}

Metric depth estimation is fundamental to robotics~\cite{9750985,9684954}, autonomous driving~\cite{ccf,fan2025depth}, and 3D reconstruction~\cite{altnerf,liu2025monosplat}. Despite the remarkable progress of monocular foundation models~\cite{moge2,dav2,unidepth,depthpro}, estimating metric depth from a single image remains ill-posed due to inherent scale and geometric ambiguities. Meanwhile, range sensors such as LiDAR, time-of-flight cameras, and stereo rigs have become increasingly prevalent. Although often sparse or incomplete, their measurements provide valuable metric references absent from images. This complementarity motivates prompted depth estimation~\cite{promptda,omnidc,metricanything,any2full}, which fuses dense image cues with such measurements, termed the depth prompt, to produce accurate metric depth, with great potential for real-world applications.

Realizing this potential, however, requires robust, high-fidelity, and low-latency estimation from depth prompts that vary in density and layout across sensors and often contain errors. Existing methods struggle to meet these requirements. They either entangle the prompt with image features~\cite{promptda,any2full,lingbotdepth}, leaving erroneous readings without an independent check, or enforce it as a hard constraint~\cite{park2024depth,marigolddc,depthlab}, propagating them into the output. To accommodate varying densities, many also pre-fill sparse prompts into dense maps~\cite{priorda,ldcm}, which spreads erroneous readings into unobserved regions and incurs extra computation. Moreover, most of them produce over-smoothed depth boundaries, limiting fidelity. Although generative methods~\cite{marigold,geowizard,lotus} alleviate this over-smoothing with pretrained diffusion priors, their fidelity remains bounded by VAE reconstruction, and iterative inference often makes them slow.

In this work, we present ADEPT (\textbf{A}ny-prompt \textbf{DEP}th genera\textbf{T}or), a pixel-space diffusion model that meets all three requirements within a single conditional generator, as shown in \cref{fig:teaser}. To handle the diversity of depth prompts, a point-set tokenizer encodes the raw readings within each patch as an unordered set, yielding tokens stable across densities and layouts without any pre-filling. To cope with their unreliability, these tokens are verified against features from an image branch that never observes the prompt. Computed independently of the prompt, these features serve as a reference for identifying erroneous readings rather than being shaped by them. The generator further weighs the verified tokens against the image features through an evidence memory. With the prompt reduced to verified evidence, depth estimation becomes conditional generation rather than completion. This allows us to repurpose a pretrained pixel-space image generator~\cite{jit}, which avoids the VAE bottleneck of latent diffusion, and we complement it with a lightweight pixel-level refiner to restore fine detail lost to patchification. Finally, single-step sampling and the pre-filling-free tokenizer together keep the overall inference latency low.

In summary, our main contributions are as follows.
\begin{itemize}
	\item We propose ADEPT, a pixel-space diffusion model that repurposes a pretrained image
	generator to estimate metric depth from any depth prompt in a single step, achieving
	robustness, high fidelity, and low latency.
	\item We design a point-set tokenizer that encodes raw readings of any density and layout
	without pre-filling, an evidence memory through which the generator weighs the prompt against
	independent image features, and a pixel-level refiner restoring detail lost to
	patchification.
	\item Trained solely on synthetic data, ADEPT achieves state-of-the-art zero-shot accuracy on
	six benchmarks with unfiltered real-sensor prompts and across diverse prompt configurations, with markedly sharper
	depth boundaries and lower latency than existing methods.
\end{itemize}

 \section{Related Work}

\begin{figure*}
	\centering
	\includegraphics[width=0.98\linewidth]{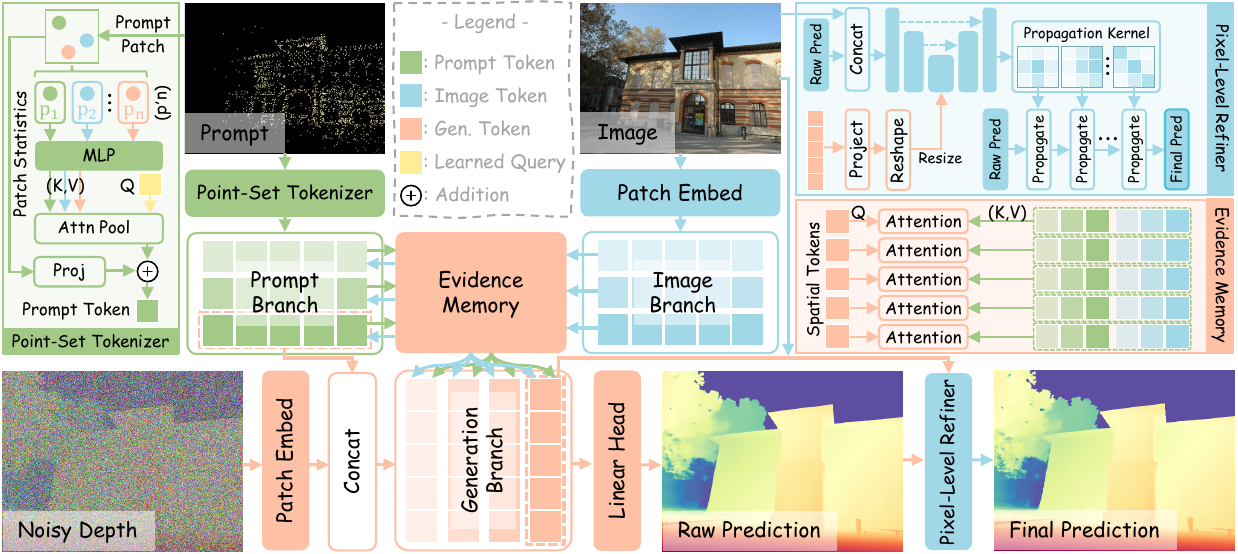}
	\caption{		
		\textbf{Overall framework of ADEPT.} A point-set tokenizer encodes raw readings into prompt
		tokens, which are refined against features from a prompt-free image branch. The generation
		branch reads both through the evidence memory to predict depth from noise in a single step,
		and a pixel-level refiner restores fine detail. The prompt and image branches show only three
		of their four levels.
	}
	\label{fig:framework}
\end{figure*}

\paragraph{Monocular Depth Estimation}
Monocular depth estimation predicts per-pixel depth from a single image. MiDaS~\cite{midas}
pioneers zero-shot transfer by training across datasets with a scale- and shift-invariant
objective, and DPT~\cite{dpt} strengthens it with a vision transformer. Depth
Anything~\cite{dav1,dav2} further scales up training with unlabeled and synthetic data, while
MoGe~\cite{moge1} extends this line to affine-invariant point maps. Despite their strong
generalization, these models recover depth only up to an unknown affine transformation. For metric
depth, Metric3D~\cite{metric3d} and UniDepth~\cite{unidepth} explicitly resolve the camera
ambiguity, Depth Pro~\cite{depthpro} targets sharp boundaries with a multi-scale vision
transformer, and MoGe-2~\cite{moge2} decouples relative geometry from global scale. Nevertheless, metric scale remains ambiguous from a single image, motivating
the use of range-sensor measurements.

\paragraph{Prompted Depth Estimation}
Prompted depth estimation resolves this ambiguity with range-sensor measurements. Classical depth
completion methods~\cite{cspn,rignet,completionformer,bpnet} densify sparse measurements under image
guidance, but are typically trained for a single sensor and generalize poorly to other prompt
patterns. Recent works build on monocular foundation models for generalization and differ mainly
in how the prompt enters the network. One line represents the prompt as a dense map, either
feeding it alongside the image~\cite{omnidc} or pre-filling it before
refinement~\cite{priorda,ldcm}, which imposes a grid structure on scattered readings. Another line
injects the prompt into the image representation, through decoder features in
PromptDA~\cite{promptda}, feature modulation in Any2Full~\cite{any2full}, joint RGB-D encoding in
LingBot-Depth~\cite{lingbotdepth}, or multi-modal fusion in MapAnything~\cite{mapanything}, so
the image features no longer provide an independent reference for the prompt. In contrast, ADEPT
encodes raw readings with a point-set tokenizer and keeps the image branch independent of the
prompt, targeting robustness to both diverse prompt patterns and erroneous readings.

\paragraph{Generative Depth Estimation}
Generative depth estimation leverages diffusion models to recover fine detail. While early
works~\cite{ddvm,diffusiondepth} train diffusion models for depth from scratch,
Marigold~\cite{marigold} repurposes a pretrained latent diffusion model for affine-invariant depth,
inspiring numerous follow-ups~\cite{geowizard,lotus,fe2e}. As these latent methods are bounded by
VAE reconstruction, Pixel-Perfect Depth~\cite{ppd} and PointDiT~\cite{pointdit} perform diffusion
directly in pixel space for sharper boundaries. Generative methods for prompted depth estimation,
however, still build mostly on latent diffusion. Marigold-DC~\cite{marigolddc} steers Marigold
toward sparse measurements at test time, while DepthLab~\cite{depthlab} and AdaDS~\cite{adads}
adapt diffusion priors to depth inpainting and super-resolution, respectively. These methods
typically enforce the prompt as a hard constraint or target a specific prompt type, and often rely
on iterative inference. In contrast, ADEPT generates depth in pixel space with a single step and
treats prompts of any pattern as evidence to be verified against the image.

\section{Preliminaries on Pixel-Space Diffusion}
\label{sec:prelim}

Flow matching~\cite{liu2022flow} learns a velocity field that transports noise to data along
straight paths. Given a data sample $\mathbf{x}$ and noise $\boldsymbol{\epsilon} \sim
\mathcal{N}(\mathbf{0}, \mathbf{I})$, the state at time $t \in [0, 1]$ is
\begin{equation}
	\mathbf{x}_t = (1 - t)\,\boldsymbol{\epsilon} + t\,\mathbf{x},
	\label{eq:interp}
\end{equation}
which moves from pure noise at $t = 0$ to clean data at $t = 1$ with velocity $\mathbf{x} -
\boldsymbol{\epsilon}$. A network is trained to predict this velocity, and samples are drawn by
integrating it from $t = 0$ to $t = 1$, typically with an Euler solver.

Pixel-space diffusion models~\cite{ppd,pointdit} apply this process to raw pixels instead of VAE
latents, avoiding the reconstruction bottleneck of the VAE. To stabilize training in this
high-dimensional space, they adopt an $\mathbf{x}$-prediction parameterization~\cite{jit}, in
which the network predicts the clean sample $\hat{\mathbf{x}}$ and is still supervised on the
induced velocity $\hat{\mathbf{v}}$,
\begin{equation}
	\hat{\mathbf{v}} = \frac{\hat{\mathbf{x}} - \mathbf{x}_t}{1 - t}, \qquad
	\mathcal{L} = \big\| \hat{\mathbf{v}} - (\mathbf{x} - \boldsymbol{\epsilon}) \big\|^2.
	\label{eq:xpred}
\end{equation}

\section{ADEPT Framework}
\label{sec:method}

ADEPT is a conditional generator designed for robust, high-fidelity, and low-latency depth
estimation. We first outline its pipeline and then detail each component.

\subsection{Overview}
\label{sec:overview}

Given an image $\mathbf{I}$ and a depth prompt $\mathcal{P} = \{(\mathbf{u}_i, d_i)\}_{i=1}^{N}$ of
sensor readings $d_i$ at pixel coordinates $\mathbf{u}_i$, we predict a dense metric depth map
$\hat{\mathbf{D}}$. Both $N$ and the layout of the readings vary across sensors, and individual
readings may be erroneous. We cast this task as conditional generation, with the data sample
$\mathbf{x}$ of \cref{sec:prelim} defined as
\begin{equation}
	\mathbf{x} = \frac{\log(1 + \mathbf{D}) - \mu}{c},
	\label{eq:encoding}
\end{equation}
where $\mu$ and $c$ are the center and half-width of the training depth distribution in log space.
The prompt readings share this encoding. As the mapping is global and fixed, decoding
$\hat{\mathbf{x}}$ directly yields metric depth without test-time alignment.

As illustrated in \cref{fig:framework}, ADEPT comprises three branches. The \emph{image branch} is
a pretrained monocular encoder~\cite{moge2} that extracts multi-level features $\mathbf{I}_1,
\dots, \mathbf{I}_4$ from $\mathbf{I}$ without observing the prompt. The \emph{prompt branch}
converts $\mathcal{P}$ into one token per image patch with a point-set tokenizer
(\cref{sec:tokenizer}) and refines these tokens through four groups of blocks, yielding
$\mathbf{P}_1, \dots, \mathbf{P}_4$. Each group lets every token attend to the image features at
its own location before self-attention, so that each reading is assessed against a reference
independent of the prompt. The \emph{generation branch}, initialized from a pretrained pixel-space
image generator~\cite{jit}, concatenates the patch embedding of the noisy state $\mathbf{x}_t$ with
$\mathbf{P}_4$ and predicts $\hat{\mathbf{x}}$ while querying the prompt and image features of all
levels through the evidence memory (\cref{sec:memory}). A pixel-level refiner (\cref{sec:refiner})
then restores the detail lost to patch-wise prediction. At inference, we take a single Euler step
from pure noise at $t = 0$, which by \cref{eq:xpred} returns $\hat{\mathbf{x}}$ directly.

\subsection{Point-Set Tokenizer}
\label{sec:tokenizer}

A depth prompt is a set of readings scattered over the image plane, with no fixed count or layout.
Representing it as a dense map, by either zero-filling or interpolation, imposes a grid structure
absent from the measurements and makes the resulting features depend on the local density. We
instead treat the readings within each image patch as a point set and encode them into a single
token.

Let $\mathcal{P}_j$ denote the readings within the $j$-th patch. Each reading is first lifted to a
point feature
\begin{equation}
	\mathbf{f}_i = \mathrm{MLP}\big(\gamma(\tilde{\mathbf{u}}_i), d_i\big),
	\label{eq:pointenc}
\end{equation}
where $\tilde{\mathbf{u}}_i$ is the coordinate of $\mathbf{u}_i$ within the patch, normalized to
$[-1, 1]$, and $\gamma(\cdot)$ is a Fourier positional encoding. The point features are then
aggregated by multi-head attention pooling with a learnable query $\mathbf{q}$ shared across
patches,
\begin{equation}
	\mathbf{t}_j = \sum_{i \in \mathcal{P}_j} \alpha_i \mathbf{W}_v \mathbf{f}_i,
	\quad
	\alpha_i = \mathrm{softmax}_{i \in \mathcal{P}_j}\big(\mathbf{q}^\top \mathbf{W}_k \mathbf{f}_i\big).
	\label{eq:pool}
\end{equation}
As the weights $\alpha_i$ are normalized within the patch, $\mathbf{t}_j$ is invariant to the
ordering of the readings and does not scale with their number. We further add to $\mathbf{t}_j$ a
linear embedding of patch statistics, namely the valid ratio, median, quartiles, and median
absolute deviation of the readings, which makes their coverage and spread explicit. Patches
without readings receive a learnable empty token, which marks missing measurements explicitly
instead of imputing them. As only observed locations are processed, the tokenizer needs no
pre-filling and its cost scales with the number of readings.

\subsection{Evidence Memory}
\label{sec:memory}

Assessing a reading requires comparing it with what the image implies at the same location, at
multiple levels of abstraction. Instead of fusing the branch features by concatenation or addition,
we organize them into a per-location memory that each token can query.

Given $L$ spatially aligned feature levels, the feature $\mathbf{z}_n^{(l)}$ of level $l$ at
location $n$ is projected into a key and a value,
\begin{equation}
	\mathbf{k}_n^{(l)} = \mathbf{W}_k^{(l)} \mathbf{z}_n^{(l)} + \mathbf{e}^{(l)},
	\quad
	\mathbf{v}_n^{(l)} = \mathbf{W}_v^{(l)} \mathbf{z}_n^{(l)},
	\label{eq:memory}
\end{equation}
where $\mathbf{e}^{(l)}$ is a learnable level embedding. A query token $\mathbf{h}_n$ then attends
over the $L$ entries at its own location,
\begin{equation}
	\mathbf{h}_n \leftarrow \mathbf{h}_n + \mathbf{W}_o \sum_{l=1}^{L}
	\mathrm{softmax}_l\!\left(\frac{\mathbf{q}_n^\top \mathbf{k}_n^{(l)}}{\sqrt{C}}\right) \mathbf{v}_n^{(l)},
	\label{eq:readout}
\end{equation}
with $\mathbf{q}_n = \mathbf{W}_q \mathbf{h}_n$ and $C$ the channel dimension. As attention is
confined to a single location, its cost is linear in the number of tokens, and each token can weigh
the levels differently. Subsequent self-attention then propagates the retrieved information across
locations.

The memory serves both branches. In the prompt branch, it holds only $\mathbf{I}_1, \dots,
\mathbf{I}_4$, keeping the reference independent of the prompt. In the generation branch, it holds
both $\mathbf{P}_1, \dots, \mathbf{P}_4$ and $\mathbf{I}_1, \dots, \mathbf{I}_4$, letting the
generator weigh the verified readings against the image while synthesizing depth. Here the readout
is inserted after several blocks as a residual with $\mathbf{W}_o$ initialized to zero, which
leaves the pretrained generator unchanged at the start of training. \cref{fig:framework} merges the
two memories for clarity.

\subsection{Pixel-Level Refiner}
\label{sec:refiner}

The generation branch decodes each $16 \times 16$ patch independently with a linear head, which
leaves faint seams along patch borders and localizes boundaries at patch rather than pixel
granularity. What is missing is not geometry but its precise spatial assignment, which the image
can resolve. We thus refine the prediction $\hat{\mathbf{x}}$ by redistributing depth among
neighboring pixels under image guidance, following spatial propagation
networks~\cite{cspn, nlspn, dyspn}, rather than regressing a residual.
Instead of propagating sparse measurements, our refiner only removes patch seams and restores
lost detail, without ever accessing the prompt.

A small U-Net encodes the image $\mathbf{I}$ and $\hat{\mathbf{x}}$, with the final tokens of the
generation branch injected at quarter resolution, and predicts a per-pixel gate $\mathbf{g}
\in (0, 1)$ and $K$ affinity kernels $\{a_k\}_{k=1}^{K}$ of size $3 \times 3$, each
normalized by a softmax over the neighborhood $\mathcal{N}(p)$ of pixel $p$. Starting from
$\mathbf{x}^{(0)} = \hat{\mathbf{x}}$, the prediction is propagated for $K$ steps,
\begin{equation}
	\mathbf{x}^{(k)}(p) = \sum_{q \in \mathcal{N}(p)} a_k(p, q)\, \mathbf{x}^{(k-1)}(q),
	\label{eq:propagate}
\end{equation}
and blended back through the gate to localize the update,
\begin{equation}
	\hat{\mathbf{x}}_{\mathrm{final}} = \hat{\mathbf{x}} + \mathbf{g} \odot
	\big(\mathbf{x}^{(K)} - \hat{\mathbf{x}}\big).
	\label{eq:gate}
\end{equation}
As every step is a convex combination of existing depths, the refiner can move a boundary or close
a seam but cannot produce values beyond the local range. Its input is detached, so its loss
does not affect the generator.

\begin{table*}
	\centering
	\caption{Zero-shot comparison on six real-sensor benchmarks. MAE is in meters, and
		$\delta_{1.1}$ and BF1 are in \%. Monocular methods (gray) are affine-aligned to the prompt as unranked references. \swatch{bestc}{Blue} and
		\swatch{secondc}{green} mark the best and second best.}
	\label{tab:main}
	\resizebox{\textwidth}{!}{\begin{tabular}{@{}lccccccccccccc}
			\toprule
			\multirow{2}{*}{Method} & \multirow{2}{*}{BF1$\uparrow$} & \multicolumn{2}{c}{KITTI}         & \multicolumn{2}{c}{ETH3D}     & \multicolumn{2}{c}{HAMMER}    & \multicolumn{2}{c}{RGB-D-D}   & \multicolumn{2}{c}{Middlebury} & \multicolumn{2}{c}{Booster}   \\ \cmidrule(lr){3-4} \cmidrule(lr){5-6} \cmidrule(lr){7-8} \cmidrule(lr){9-10} \cmidrule(lr){11-12} \cmidrule(l){13-14} 
			&                                & MAE$\downarrow$ & $\delta_{1.1} \uparrow$ & MAE$\downarrow$ & $\delta_{1.1} \uparrow$ & MAE$\downarrow$ & $\delta_{1.1} \uparrow$ & MAE$\downarrow$ & $\delta_{1.1} \uparrow$ & MAE$\downarrow$   & $\delta_{1.1} \uparrow$  & MAE$\downarrow$ & $\delta_{1.1} \uparrow$ \\ \midrule
			\textcolor{gray}{MoGe-2-L\venue{(NeurIPS'25)}} & \textcolor{gray}{29.5} & \textcolor{gray}{0.943} & \textcolor{gray}{89.6} & \textcolor{gray}{0.299} & \textcolor{gray}{86.8} & \textcolor{gray}{0.015} & \textcolor{gray}{97.6} & \textcolor{gray}{0.058} & \textcolor{gray}{94.1} & \textcolor{gray}{0.056} & \textcolor{gray}{96.1} & \textcolor{gray}{0.049} & \textcolor{gray}{92.8} \\
			\textcolor{gray}{DA3-G\venue{(ICLR'26)}} & \textcolor{gray}{17.9} & \textcolor{gray}{1.432} & \textcolor{gray}{79.5} & \textcolor{gray}{0.300} & \textcolor{gray}{87.0} & \textcolor{gray}{0.018} & \textcolor{gray}{95.7} & \textcolor{gray}{0.088} & \textcolor{gray}{86.2} & \textcolor{gray}{0.064} & \textcolor{gray}{94.5} & \textcolor{gray}{0.058} & \textcolor{gray}{90.6} \\
			\textcolor{gray}{PointDiT-L\venue{(ICML'26)}} & \textcolor{gray}{27.4} & \textcolor{gray}{1.388} & \textcolor{gray}{78.9} & \textcolor{gray}{0.301} & \textcolor{gray}{86.8} & \textcolor{gray}{0.022} & \textcolor{gray}{95.3} & \textcolor{gray}{0.067} & \textcolor{gray}{92.0} & \textcolor{gray}{0.056} & \textcolor{gray}{96.1} & \textcolor{gray}{0.050} & \textcolor{gray}{92.8} \\ \midrule
			OMNI-DC\venue{(ICCV'25)}                 & 6.0                            & \best{0.272}  & \second{98.1}              & 0.166           & 93.1                    & 0.035           & 85.6                    & 0.037           & 97.4                    & 0.099             & 88.7                     & 0.110           & 80.9                    \\
			MG-DC\venue{(ICCV'25)}             & 7.5                            & 0.736           & 91.1                    & 2.503           & 56.8                    & 0.029           & 89.2                    & 0.037           & 97.5                    & 0.219             & 80.5                     & 0.242           & 75.7                    \\
			PriorDA\venue{(ICLR'26)}                 & 3.3                            & 0.406           & 96.5                    & 0.267           & 91.2                    & 0.055           & 74.9                    & 0.037           & 97.7                    & 0.151             & 82.6                     & 0.111           & 83.3                    \\
			MapAny\venue{(3DV'26)}            & 5.7                            & 0.843           & 93.1                    & 0.548           & 70.7                    & 0.031           & 88.3                    & 0.051           & 96.9                    & 0.096             & 92.8                     & 0.086           & 88.4                    \\
			LDCM\venue{(ICLR'26)}                    & 5.8                            & 0.321           & \second{98.1}              & 0.121           & 95.1                    & 0.029           & 88.7                    & 0.037           & 97.4                    & 0.088             & 90.2                     & 0.102           & 85.8                    \\
			Any2Full\venue{(ECCV'26)}                & 12.3                           & 0.479           & 96.8                    & 0.295           & 90.0                    & 0.028           & 89.4                    & \second{0.034}     & \second{98.1}              & 0.057             & 93.7                     & 0.075           & 90.3                    \\
			LB-Depth\venue{(ECCV'26)}           & \second{26.3}                     & 1.083           & 89.3                    & \second{0.109}     & \second{97.2}              & \second{0.015}     & \second{95.8}              & 0.054           & 97.6                    & \second{0.040}       & \second{96.3}               & \second{0.025}     & \second{96.7}              \\ \midrule
			\textbf{ADEPT (Ours)}   & \best{33.0}                  & \second{0.314}     & \best{98.3}           & \best{0.070}  & \best{97.9}           & \best{0.010}  & \best{98.4}           & \best{0.031}  & \best{98.6}           & \best{0.027}    & \best{97.9}            & \best{0.022}  & \best{97.0}           \\ \bottomrule
		\end{tabular}
	}
\end{table*}

\subsection{Implementation Details}
\label{sec:training}

\paragraph{Model configuration}
The image branch is the ViT-B encoder of MoGe-2~\cite{moge2}, and the generation branch is
JiT-B/16~\cite{jit} pretrained for image generation on ImageNet~\cite{imagenet}. Both are initialized from their
pretrained weights. The prompt branch comprises 12 self-attention blocks in four groups, each
producing one level of prompt features, and is trained from scratch. The full model has 328M
parameters. At inference, the input is downscaled to a short side of at most 512 pixels, and depth
is generated in a single step.

\paragraph{Training data}
On top of these pretrained weights, ADEPT is trained solely on synthetic data from
RobbySim~\cite{lingbotdepth}, Hypersim~\cite{hypersim}, LightWheelOCC~\cite{lightwheelocc},
MVS-Synth~\cite{mvssynth}, OmniWorld-Game~\cite{omniworld}, and VKITTI2~\cite{vkitti}, which cover
indoor, driving, and in-the-wild scenes with about 1.4M samples in total. Since no dataset captures
the same scene with many sensors, we synthesize prompts from the ground-truth depth in two steps.
We first degrade the dense depth map with noise, morphological operations, and clustered erroneous
readings, so that it deviates from the true geometry as real sensor readings do. We then sample the
degraded map in patterns mimicking real prompts, including random points, structure-from-motion
keypoints, LiDAR scanlines, downsampled grids, and continuous missing regions.

\paragraph{Two-stage training}
Propagating metric scale from a few readings and judging whether a reading is trustworthy are
distinct skills, which ADEPT acquires in two stages. The first stage trains the image and prompt
branches with a linear readout head on clean prompts, sampled without degradation. The second stage
initializes both branches from the first, attaches the generation branch and the refiner, and
trains on degraded prompts. Both alternatives to this schedule, namely single-stage training and
degrading the prompts in both stages, are less accurate, as analyzed in \cref{sec:ablation}.

\paragraph{Objective}
Following PointDiT~\cite{pointdit}, we sample $t$ from a logit-normal distribution and set $t = 0$
with probability $p_0$ to match the single-step inference input. Besides the flow objective of
\cref{eq:xpred}, we supervise the depth gradients and add a term around the prompt locations that
encourages the output to follow trustworthy readings. All losses are applied to both
$\hat{\mathbf{x}}$ and $\hat{\mathbf{x}}_{\mathrm{final}}$ with equal weight. Full
definitions and hyperparameters are in the supplementary material.

 \section{Experiments}
\label{sec:experiments}

\subsection{Experimental Setup}
\label{sec:setup}

\begin{figure*}
	\centering
	\includegraphics[width=0.992\linewidth]{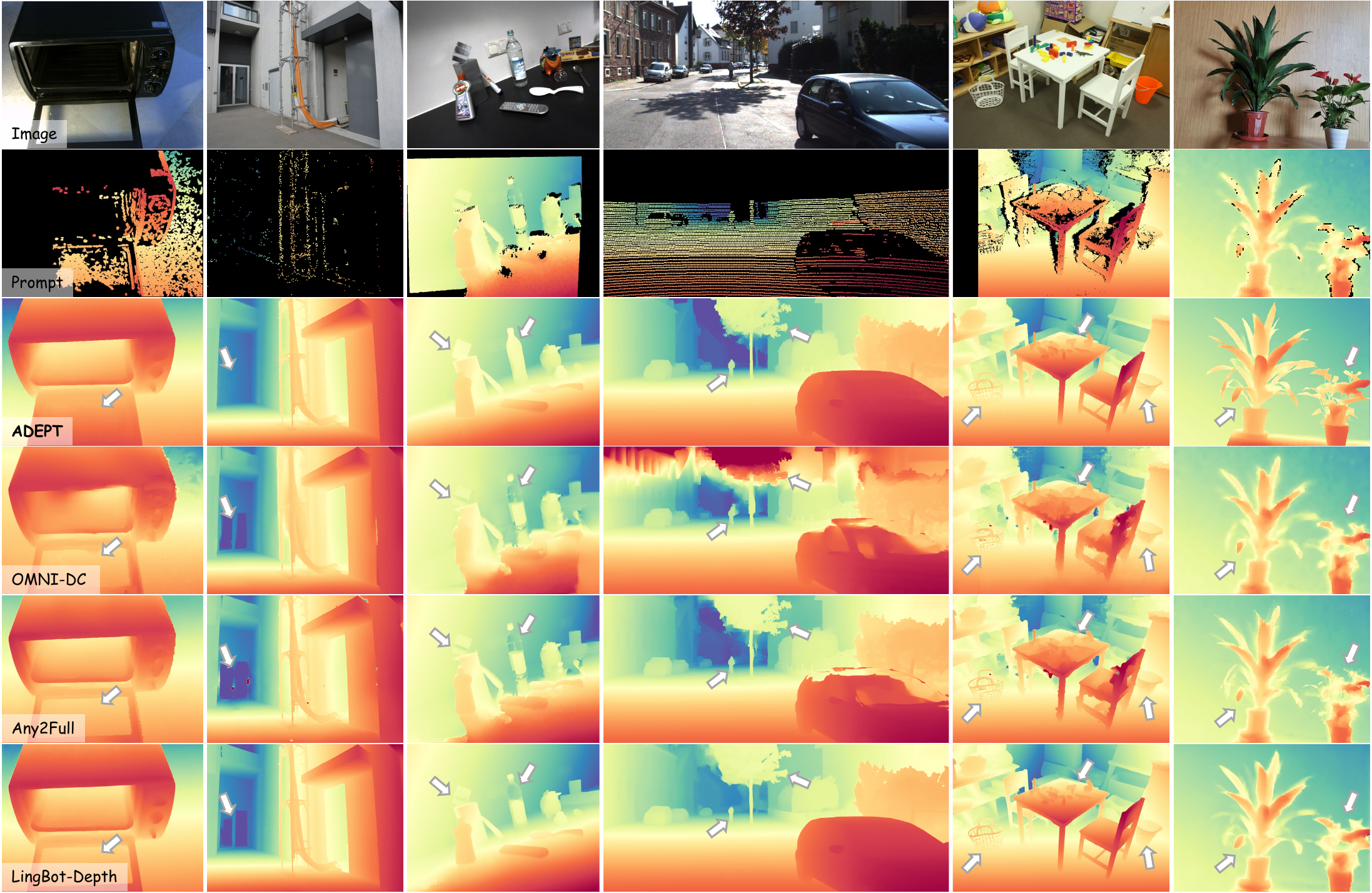}
	\caption{		
		Qualitative comparison on Booster, ETH3D, HAMMER, KITTI, Middlebury, and RGB-D-D (from left to
		right). Arrows mark regions of notable difference, and black pixels in the prompt denote
		missing readings.
	}
	\label{fig:qualitative}
\end{figure*}

\paragraph{Benchmarks}
We evaluate a single model zero-shot on six real-sensor benchmarks, without any fine-tuning or
prompt filtering.
The prompts are 64-beam LiDAR scans on KITTI~\cite{kitti}, COLMAP SfM points on
ETH3D~\cite{eth3d}, solid-state LiDAR (RealSense L515) depth on HAMMER~\cite{hammer},
$192 \times 144$ phone ToF depth on RGB-D-D~\cite{rgbdd}, and passive stereo disparities on
Middlebury~\cite{middlebury} (SGBM) and Booster~\cite{booster} (block matching). They range from
under 1\% to over 80\% in coverage, and up to 10.5\% of their readings deviate from the ground
truth by more than 10\%. Such errors are sensor- and scene-dependent and hard to reproduce
with the simulated noise common in prior evaluations.

\paragraph{Metrics}
We report the mean absolute error (MAE) in meters, the scale-independent absolute relative error
(AbsRel) for averages across benchmarks, and
$\delta_{1.1}$, the percentage of pixels predicted within a factor of 1.1 of the
ground truth. Boundary
sharpness is measured by the scale-invariant boundary F1 (BF1) of Depth
Pro~\cite{depthpro}, computed at $512 \times 512$ on valid pixel pairs
and averaged over HAMMER and Booster, whose ground truth is reliable at depth edges.

\subsection{Comparison with State-of-the-Art Methods}
\label{sec:comparison}

\paragraph{Baselines}
We compare ADEPT with seven prompted methods, namely OMNI-DC~\cite{omnidc}, Marigold-DC
(MG-DC)~\cite{marigolddc}, PriorDA~\cite{priorda}, MapAnything (MapAny)~\cite{mapanything},
LDCM~\cite{ldcm}, Any2Full~\cite{any2full}, and LingBot-Depth (LB-Depth)~\cite{lingbotdepth}. As
image-only references, we also report the monocular MoGe-2~\cite{moge2}, Depth Anything 3
(DA3)~\cite{dav3}, and PointDiT~\cite{pointdit}, whose predictions are aligned to the prompt by a
robust affine fit and excluded from ranking. All methods use their official weights and inference
settings.

\begin{table*}
	\centering
	\caption{Zero-shot robustness to the depth prompt (MAE in meters). Each group varies one prompt factor on the same scenes, namely the SfM density on ETH3D, the sensor on HAMMER, the ToF resolution on RGB-D-D, and the stereo algorithm on Middlebury.}
	\label{tab:robust}
	\setlength{\tabcolsep}{10pt}
	\resizebox{\textwidth}{!}{\begin{tabular}{@{}lcccccccccccc}
			\toprule
			\multirow{2}{*}{Method} & \multicolumn{3}{c}{ETH3D (Density)}          & \multicolumn{3}{c}{HAMMER (Sensor)}              & \multicolumn{3}{c}{RGB-D-D (Resolution)}     & \multicolumn{3}{c}{Middlebury (Stereo)}          \\ \cmidrule(lr){2-4} \cmidrule(lr){5-7} \cmidrule(lr){8-10} \cmidrule(l){11-13} 
			& 100\%          & 50\%           & 25\%           & D435           & L515           & ToF            & Native         & $\times$8      & $\times$16     & SGBM           & BM             & ELAS           \\ \midrule
			OMNI-DC\venue{(ICCV'25)}                 & 0.166          & 0.156          & 0.155          & 0.040          & 0.035          & 0.103          & 0.037          & 0.036          & 0.034          & 0.099          & 0.090          & 0.088          \\
			PriorDA\venue{(ICLR'26)}                 & 0.267          & 0.234          & 0.244          & 0.051          & 0.055          & 0.084          & 0.037          & 0.036          & 0.034          & 0.151          & 0.127          & 0.158          \\
			MapAny\venue{(3DV'26)}             & 0.548          & 0.591          & 0.641          & 0.035          & 0.031          & 0.034          & 0.051          & 0.055          & 0.089          & 0.096          & 0.089          & 0.103          \\
			LDCM\venue{(ICLR'26)}                    & 0.121          & \second{0.118}    & \second{0.124}    & 0.036          & 0.029          & 0.061          & 0.037          & 0.036          & \second{0.033}    & 0.088          & 0.079          & 0.075          \\
			Any2Full\venue{(ECCV'26)}                & 0.295          & 0.275          & 0.298          & 0.029          & 0.028          & 0.030          & \second{0.034}    & \second{0.034}    & \second{0.033}    & 0.057          & \second{0.040}    & 0.071          \\
			LB-Depth\venue{(ECCV'26)}           & \second{0.109}    & \second{0.118}    & 0.133          & \second{0.023}    & \second{0.015}    & \second{0.020}    & 0.054          & 0.037          & 0.038          & \second{0.040}    & \second{0.040}    & \second{0.057}    \\ \midrule
			\textbf{ADEPT (Ours)}   & \best{0.070} & \best{0.080} & \best{0.090} & \best{0.021} & \best{0.010} & \best{0.016} & \best{0.031} & \best{0.031} & \best{0.031} & \best{0.027} & \best{0.021} & \best{0.042} \\ \bottomrule
		\end{tabular}
	}
	\vskip -0.05in
\end{table*}

\paragraph{Quantitative comparison}
As shown in \cref{tab:main}, ADEPT achieves the best $\delta_{1.1}$ on all six benchmarks and the
lowest MAE on five, ranking second only on KITTI. Over the strongest competitor on each benchmark,
it reduces MAE by 36\% on ETH3D, 33\% on HAMMER, and 32\% on Middlebury. This advantage is
consistent across sensors, whereas the strongest baseline varies by benchmark. OMNI-DC and LDCM
perform well on the LiDAR prompts of KITTI but degrade on the error-prone prompts of HAMMER and
Booster, while LingBot-Depth shows the opposite trend, with an MAE more than three times ours on
KITTI. ADEPT also produces markedly sharper boundaries. Its BF1 of 33.0 is 25\% higher than that
of LingBot-Depth, while all other prompted methods stay below 13. It even surpasses the monocular
MoGe-2 ViT-L by 12\%, although our image branch builds on the smaller ViT-B variant.

\paragraph{Qualitative comparison}
\Cref{fig:qualitative} presents visual comparisons on all six benchmarks. The first three samples
contain transparent or reflective surfaces, where the prompt is missing or erroneous. In the third
sample, the readings on the glass bottle pass through it and capture the background. ADEPT does
not follow these readings and preserves the shape of the bottle, whereas the baselines either
follow them or blur the bottle into its surroundings. The last three samples highlight fine detail.
ADEPT recovers the foliage and pedestrians on KITTI, the basket and toy blocks on Middlebury, and
the thin leaves on RGB-D-D, which the baselines oversmooth or partially miss.

\begin{figure}
	\vskip -0.04in
	\centering
	\includegraphics[width=\linewidth]{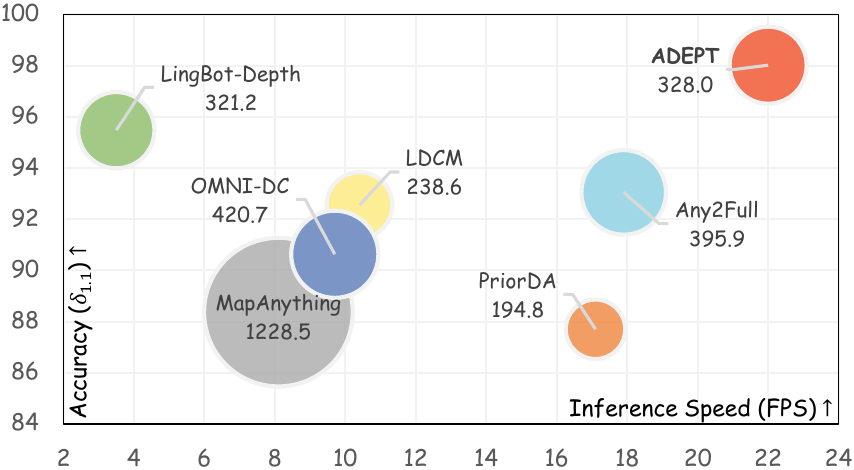}
	\caption{		
		Efficiency comparison. Bubble area indicates the number of parameters (M, labeled below each method
		name). Both speed and parameters include the required auxiliary models.
	}
	\label{fig:efficiency}
	\vskip -0.05in
\end{figure}

\paragraph{Robustness}
\Cref{tab:robust} varies one factor of the prompt at a time. ADEPT achieves the lowest MAE in all
12 configurations, whereas the baselines fluctuate with the prompt. For instance, the
error of OMNI-DC grows 2.6 times from the D435 to the ToF sensor on HAMMER, and that of MapAnything
grows by 75\% as the ToF resolution decreases on RGB-D-D, where ADEPT keeps an MAE of 0.031 at all
three resolutions. On ETH3D, ADEPT with only a quarter of the SfM points remains more accurate than
every baseline with the full set. On Middlebury, ELAS interpolates dense but partly erroneous
disparities, yet ADEPT reduces the MAE of the second-best LingBot-Depth by 26\%.

\paragraph{Efficiency}
\Cref{fig:efficiency} plots the average $\delta_{1.1}$ over the six benchmarks against inference
speed, measured in FP32 on an RTX 5090 at $512 \times 512$ resolution with 10\% prompt density.
ADEPT runs at 22.0 FPS, the fastest among all methods, while being the most accurate. This
advantage does not come from model size. LingBot-Depth has a similar parameter count (321M vs.\
328M) yet is over six times slower, and the larger Any2Full, OMNI-DC, and MapAnything trail in
both accuracy and speed. PriorDA and LDCM are smaller, but they additionally run auxiliary depth
priors and pre-fill the prompt, which makes them slower.

\subsection{Ablation Study}
\label{sec:ablation}

\paragraph{Modules and training scheme}
\Cref{tab:ablation} ablates modules and training schemes. The monocular MoGe-2 ViT-B (a),
affine-aligned to the prompt as in \cref{tab:main}, reaches an AbsRel of 0.0408, and thus global
alignment alone falls far short of ADEPT. The first-stage model (b) is similarly inaccurate. It
has only seen clean prompts, whereas the same model trained on degraded prompts halves this error
(\cref{tab:cond}, (d)). The multi-level evidence mainly improves metric accuracy, as removing
the memory from the generation branch (c) leaves BF1 unchanged but raises AbsRel from 0.0156 to
0.0163. The refiner instead sharpens depth boundaries, since removing it (d) barely affects AbsRel
but lowers BF1 from 33.0 to 24.4.
Among the training variants, training the generation branch from scratch (e) is the most harmful,
raising AbsRel to 0.0171 and lowering BF1 to 31.2, indicating that the image-generation prior
benefits depth estimation. Replacing flow matching with regression (f), trained only at
$t=0$, also degrades all three metrics. Learning the full denoising process
therefore helps even single-step prediction. Finally, both alternatives to our two-stage schedule are
less accurate. We attribute this to mismatched starting states in (g), where a randomly
initialized prompt branch joins two pretrained branches, and to the missing clean stage in (h),
where the prompt branch has no clean prompts to learn propagation from and suppresses erroneous
readings before the generator can verify them.

\begin{table}
	\centering
	\resizebox{\linewidth}{!}{\begin{tabular}{c l ccc}
			\toprule
			& Variant & BF1$\uparrow$ & AbsRel$\downarrow$ & $\delta_{1.1}\uparrow$ \\
			\midrule
			\multirow{4}{*}{\rotatebox{90}{\footnotesize \emph{Module}}}
			& (a) MoGe-2 ViT-B                     & 26.6 & 0.0408 & 90.3 \\
			& (b) First-stage model                &  6.6 & 0.0420 & 93.1 \\
			& (c) w/o memory in generator          & \textbf{33.0} & 0.0163 & 97.8 \\
			& (d) w/o refiner                      & 24.4 & 0.0157 & \textbf{98.0} \\
			\midrule
			\multirow{4}{*}{\rotatebox{90}{\footnotesize \emph{Training}}}
			& (e) Generator from scratch           & 31.2 & 0.0171 & 97.7 \\
			& (f) Regression objective             & 32.3 & 0.0164 & 97.9 \\
			& (g) Single-stage training            & 32.7 & 0.0160 & 97.9 \\
			& (h) Degraded prompts in both stages  & 32.4 & 0.0162 & 97.9 \\
			\midrule
			\multicolumn{2}{l}{\textbf{ADEPT (full)}} & \textbf{33.0} & \textbf{0.0156} & \textbf{98.0} \\
			\bottomrule
		\end{tabular}
	}
	\caption{Ablation study on modules and training scheme. AbsRel and $\delta_{1.1}$ (\%) are averaged over the six benchmarks.}
	\label{tab:ablation}
	\vskip -0.08in
\end{table}

\paragraph{Conditioning path}
\Cref{tab:cond} compares conditioning paths on first-stage models. Replacing our point-set
tokenizer with a patch embedding (a), which treats the sparse prompt as a dense image and mixes
valid readings with the empty pixels around them, increases AbsRel from 0.0208 to 0.0225.
Pre-filling these pixels before the patch embedding as in PriorDA~\cite{priorda} (b) brings no
improvement, suggesting that the monocular prior used for filling adds little beyond the image
branch. Coupling the two branches (c), by adding the prompt tokens to the image tokens at several
backbone layers, is the most harmful and more than doubles AbsRel. As (c) and (d) differ only
in this coupling, the loss stems from image features shaped by the prompt, which no longer
provide an independent reference, as analyzed below.

\begin{table}
	\centering
	\setlength{\tabcolsep}{6pt}
	\resizebox{\linewidth}{!}{\begin{tabular}{lcccc}
			\toprule
			Tokenizer & Pre-fill & Decoupled & AbsRel$\downarrow$ & $\delta_{1.1}\uparrow$ \\
			\midrule
			(a) Patch            & \xmark & \cmark & 0.0225 & 96.2 \\
			(b) Patch            & \cmark & \cmark & 0.0224 & 96.3 \\
			(c) Point-set        & \xmark & \xmark & 0.0478 & 91.1 \\
			\midrule
			(d) Point-set (ours) & \xmark & \cmark & \textbf{0.0208} & \textbf{96.7} \\
			\bottomrule
		\end{tabular}
	}
	\caption{Ablation study on the conditioning path, using first-stage models with a linear readout trained on degraded prompts. AbsRel and $\delta_{1.1}$ (\%) are averaged over the six benchmarks.}
	\label{tab:cond}
\end{table}

\begin{figure}
	\centering
	\includegraphics[width=\linewidth]{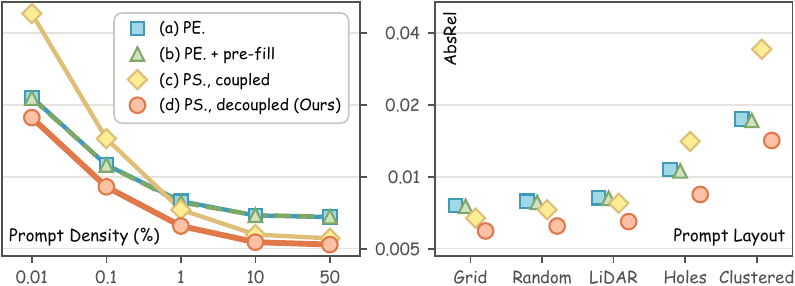}
	\caption{Robustness of conditioning paths to prompt density and layout. AbsRel (log scale) is averaged over four benchmarks. PE.\ and PS.\ denote patch embedding and point-set tokenizer.}
	\label{fig:tokenizer}
	\vskip -0.05in
\end{figure}

\Cref{fig:tokenizer} further evaluates these variants under controlled prompt density and layout,
with clean prompts sampled from the dense ground truth of HAMMER, Middlebury, RGB-D-D, and Booster.
Prompts are sampled either randomly at 0.01--50\% density or in five layouts at 1\% density, where
\emph{Holes} leaves large regions empty and \emph{Clustered} concentrates the points in a few
small areas. Our design (d) achieves the lowest error at every density and layout. The
patch-embedding variants (a) and (b) nearly coincide and stay consistently above (d),
indicating that pre-filling does not help even with clean prompts. The coupled variant (c) approaches (d) on dense
prompts, but its error exceeds twice that of (d) at 0.01\% density and rises sharply on the Holes
and Clustered layouts. This is consistent with image features that depend on the prompt, whereas
a decoupled image branch is unaffected by its density and layout.

\begin{figure}
	\vskip -0.02in
	\centering
	\includegraphics[width=\linewidth]{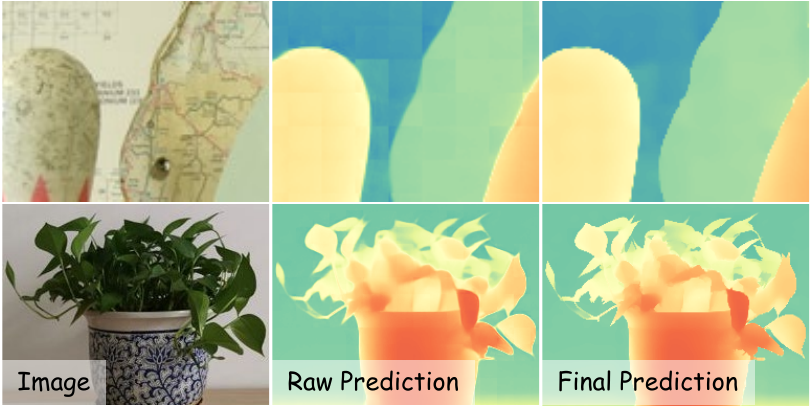}
	\caption{Effect of the pixel-level refiner. The raw prediction shows patch seams on smooth surfaces (top) and blurred boundaries around thin structures (bottom), which the refiner corrects.}
	\label{fig:refiner_vis}
	\vskip -0.02in
\end{figure}

\paragraph{Pixel-level refiner}
\Cref{fig:refiner_vis} visualizes the effect of the refiner. As the generation branch decodes
each $16\times16$ patch independently, its raw prediction $\hat{\mathbf{x}}$ shows faint seams
along patch borders on smooth surfaces, such as the wall in the top example, and blurs the
boundaries of thin structures, such as the leaves in the bottom example. The refiner removes the
seams and restores sharp boundaries aligned with the image. Since it only redistributes depth
among neighboring pixels, it corrects these local artifacts while leaving the overall geometry
unchanged, consistent with \cref{tab:ablation}, where removing the refiner (d) barely affects
AbsRel but lowers BF1.

\begin{figure}
	\centering
	\includegraphics[width=\linewidth]{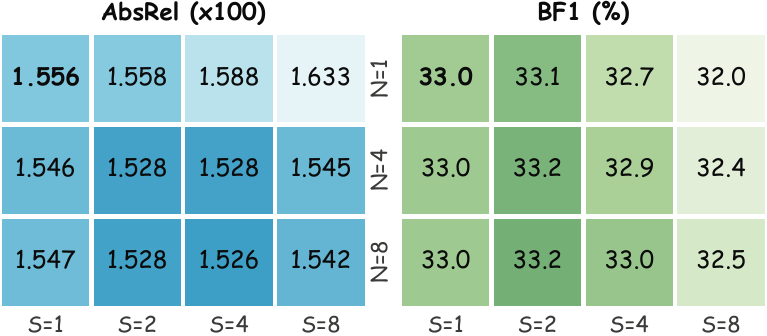}
	\caption{Multi-step sampling with multi-sample aggregation. $S$ and $N$ are the numbers of Euler steps and samples, aggregated by the per-pixel median. Darker is better, and bold marks the default.}
	\label{fig:multistep}
	\vskip -0.05in
\end{figure}

\paragraph{Multi-step sampling}
Flow matching also allows multi-step sampling and drawing multiple samples from different initial
noise. \Cref{fig:multistep} examines both, with $S$ sampling steps and $N$ samples aggregated by
their per-pixel median. With a single step, the number of samples hardly matters, as AbsRel stays
around 0.0155 and BF1 at 33.0 for all $N$. This is consistent with the single-step output,
predicted from pure noise, approximating the posterior mean and thus varying little across samples.
With a single sample, more steps instead degrade the result, raising AbsRel to 0.0163 and lowering
BF1 to 32.0 at $S=8$, as each sample then carries sampling variance. Aggregating several
multi-step samples averages out this variance and slightly surpasses the single-step result,
reaching the lowest AbsRel of 0.0153 at $S=4$ and $N=8$. However, this gain of about 2\% requires
eight samples at 96\,ms each, against 46\,ms for a single step. We therefore adopt single-step inference by default for
the best trade-off between accuracy and latency.

 \section{Conclusion}
\label{sec:conclusion}

We presented ADEPT, a pixel-space diffusion model that generates sharp metric depth from any depth
prompt in a single step. It encodes raw readings of any density and layout with a point-set
tokenizer, verifies them against an image branch that never sees the prompt, and generates depth
with a pretrained pixel-space image generator and a lightweight pixel-level refiner. Trained solely
on synthetic data, ADEPT achieves state-of-the-art zero-shot accuracy on six real-sensor
benchmarks, with sharper boundaries and lower latency than existing methods.
 
\section*{LLM Usage Statement}
We used Claude, accessed through Claude Code, in two parts of this work. For the
writing, it helped draft, revise, and shorten the text. For the research, it helped implement and debug the training,
evaluation, and plotting code. The
core idea, the method, and the experimental design originate from the authors, who also verified
all results and claims and take full responsibility for the content of this paper.

{
    \small
    \bibliographystyle{ieeenat_fullname}
    \bibliography{reference}
}

\end{document}